\documentclass[twocol]{ametsocv6.2}
\usepackage{float}
\makeatletter
\renewcommand{\p@subsection}{\thesection}
\makeatother
\title{DownViT: A CRPS-Based Alternative to Generative Models for Climate Precipitation Downscaling}

\authors{Carlota García-Fernández\correspondingauthor{Carlota García-Fernández, garciafdez@ifca.es}\aff{a}, Jose González-Abad\aff{a}, Jorge Baño-Medina\aff{a} and José Manuel Gutiérrez\aff{a}}

\affiliation{\aff{a}Instituto de Física de Cantabria (IFCA), CSIC-Universidad de Cantabria, Santander, Spain}

\abstract{Generative deep learning methods have recently shown promising results in precipitation downscaling, particularly in their ability to reproduce extremes and fine-scale spatial structures. However, these methods typically require extensive hyperparameter optimization and substantial computational resources. We propose DownViT, a simple CRPS-based ensemble extension of a Vision Transformer that injects stochasticity by concatenating noise across different layers of the architecture, thereby transforming a deterministic downscaling architecture into an ensemble generator. Ensemble members are obtained from independent forward passes, avoiding the iterative inference required by methods such as diffusion models. To enhance spatial consistency, we adopt an augmented CRPS loss function combining grid-box and spectral terms through a weighting factor. Comparisons with state-of-the-art downscaling models from the CORDEX-ML-Bench show that DownViT reliably reproduces precipitation extremes, preserves spatial coherence across precipitation regimes, and achieves performance comparable to that of more complex generative approaches. Furthermore, the architecture scales naturally with model size and supports multivariable extensions, providing a computationally efficient and extensible framework for probabilistic precipitation downscaling.}

\begin{document}

\maketitle

\sigstatement
Global climate models are too coarse to resolve precipitation change at local scales. Regional climate models provide this detail, but they are too expensive to run for every model and scenario. Machine learning emulators offer a cheaper alternative, yet the most accurate ones are expensive to train and run. In this study, we present DownViT, a model that generates high-resolution precipitation fields at lower computational cost while avoiding the limitations of cheaper alternatives. Evaluated over the European Alps within CORDEX-ML-Bench, an international benchmark for these methods, DownViT reproduces precipitation extremes and fine-scale spatial structure at levels comparable to the leading models, at a substantially lower computational cost, making it practical to produce large ensembles of regional climate projections.

\section{Introduction}

Deep Learning (DL) has emerged as a promising cost-efficient approach for climate downscaling and several methods have recently been proposed to downscale global climate projections \citep{rampal_2024,sun2024deep}. First approaches built on the traditional observational-based Perfect Prognosis statistical downscaling framework, using large-scale reanalysis variables as predictors (e.g., geopotential height, air temperature or specific humidity) to estimate high-resolution observational variables of interest (e.g., surface temperature or precipitation in stations or interpolated grids) \citep{maraun2018statistical}. More recently, DL methods have also been applied to emulate the high-resolution output of Regional Climate Models (RCMs) building on  coarser-scale model inputs, an approach commonly referred to as ``RCM emulation'' \citep{kendon2025potential}. These models can be trained using both historical and future model outputs, making this approach  particularly well suited for climate change applications, where robustness under conditions beyond the target climate is a key requirement \citep{kendon2025potential}. In this sense, RCM emulators can be viewed as a computationally efficient complement to dynamical downscaling, potentially enabling the generation of large ensembles at a fraction of the computational cost of running the corresponding RCM simulations \citep{addison2026machine,rampal2026downscaling}.

Some of the earliest efforts for RCM emulation applied deterministic convolutional architectures \citep{doury2023regional,doury_2024,bano2024transferability} and were trained minimizing an MSE-like deterministic loss to estimate the expected value of the conditional distribution rather than the distribution itself \citep{goodfellow_deep_2016}. This tends to produce overly smooth or blurry predictions, which is particularly problematic for variables such as precipitation, where extremes and localized events matter most for impact assessment. Some proposed solutions estimated the conditional distributions at a grid-box level by minimizing the negative log-likelihood of a prescribed distribution known to describe the variable of interest (e.g., a Bernoulli-Gamma distribution for precipitation) \citep{bano_configuration_2020,bano_2022}. 
However, the lack of explicit modeling of spatial dependencies leads to noisy and spatially incoherent realizations when sampling from the learned conditional distributions \citep{gonzalez_2025}.

More recently, inspired by advances in fields such as computer vision \citep{bond2021deep,yang2023diffusion}, statistical downscaling and RCM emulation have increasingly been framed as generative or probabilistic problems. These approaches aim to approximate the full multivariate conditional distribution, allowing to sample high-resolution fields consistent with a given large-scale predictor state. Proposed methods range from Generative Adversarial Networks (GANs) \citep{rampal_2025,rampal2026downscaling} to more recent diffusion and flow-matching models \citep{addison2026machine,legasa2026regional,wetherell2026flow,esquivel2026climdit}, with the latter two performing best in recent benchmarking studies \citep{rampal_2026a}. These generative models are particularly promising for challenging variables such as precipitation, for which they can generate spatially coherent fields that better capture extremes and fine-scale spatial variability that deterministic approaches tend to smooth out.

However, these advantages come with important practical limitations. GANs, diffusion and flow-matching models can be difficult and computationally expensive to train and tune, often involving a relatively large number of hyperparameters, with GANs additionally affected by challenges associated with adversarial training and convergence issues \citep{goodfellow_gan_2014}. Moreover, these approaches, particularly diffusion-based models, require substantially more computation at inference time. While this additional cost may be affordable for individual experiments or research applications, it can become a significant bottleneck when the objective is to emulate regional projections over large domains and long periods across scenarios, as required in initiatives such as CORDEX \citep{rampal_2026a}.

In this work, we propose DownViT, a simple and computationally efficient model for RCM emulation that extends the widely used Vision Transformer (ViT) architecture with training based on the Continuous Ranked Probability Score (CRPS) loss. By minimizing the CRPS, DownViT targets conditional predictive distributions rather than point estimates, enabling the generation of multivariate high-resolution fields conditioned on the large-scale predictor state, with spatial dependencies represented through the model architecture and explicitly constrained by a spectral term that evaluates the CRPS in the Fourier domain. 

Its transformer-based architecture is readily scalable, since self-attention and patch-based tokenisation scale predictably with model size and data, allowing model complexity to increase with the computational resources available. Moreover, its CRPS-based probabilistic formulation enables the model to generate a complete realization in a single forward pass at inference time, making it considerably less computationally demanding than iterative generative approaches, like diffusion or flow-matching models \citep{mardani_2025, wetherell2026flow}, which approximate the joint conditional distribution through an iterative sampling procedure.

We train and evaluate DownViT over some of the benchmark datasets included in the recently released CORDEX-ML-Bench \citep{rampal_2026a}, to which an early version of the model also contributed. 
DownViT improves the representation of precipitation extremes, spatial coherence, and fine-scale spatial variability relative to its deterministic counterparts, particularly standard Vision Transformers and convolutional-based architectures. Despite its relative simplicity, DownViT performs comparably to more complex generative approaches, as shown by comparisons with selected representative methods whose results are reported in the CORDEX-ML-Bench.

\section{Experimental Framework}
\label{sec:EF}

\subsection{Data}
\label{sec:data}

In this work we rely on the data provided for the RCM emulator experiment in CORDEX-ML-Bench over the European Alps domain \citep{rampal_2026a}. Precipitation across this region is shaped by the interaction between large-scale atmospheric circulation and the complex Alpine topography, resulting in pronounced spatial and seasonal contrasts. During winter, precipitation is primarily associated with interaction of the synoptic-scale frontal systems with the orographic forcing, with Atlantic westerlies generally affecting the northern and western Alps and Mediterranean flows influencing the southern slopes. In summer, precipitation is more strongly governed by convection, which is triggered or enhanced by daytime surface heating and atmospheric instability, producing localized and often intense rainfall. Spring and autumn exhibit mixed regimes in which frontal and convective processes frequently coexist. These distinct regimes make the region especially challenging for precipitation modelling because they span spatial scales ranging from broad synoptic systems to highly localized convective storms.

Predictors are provided on a coarse $16 \times 16$ grid at $2^\circ$ resolution (approx. 200 km) and targets on a $128 \times 128$ grid at approximately $10$ km ($0.11^\circ$), an effective $20\times$ increase in spatial resolution. The predictor set comprises five large-scale fields: geopotential, temperature, specific humidity, and the zonal and meridional wind components, at the 850, 700, and 500 hPa levels. Although the benchmark also provides maximum temperature as a target variable, in this work we focus solely on precipitation, given its greater difficulty as a downscaling variable \citep{rampal_2026a, rampal_2024, gonzalez_2025}. Following the perfect framework, these predictors are obtained by remapping the driving RCM output to the coarse grid, so that the low and high resolution fields remain spatially and temporally aligned throughout training and evaluation. Before being passed to the model, predictors are standardized variable by variable and grid box by grid box, subtracting the mean and dividing by the standard deviation computed over the training period, following common practice in both machine learning \citep{hastie2009elements,goodfellow_deep_2016} and statistical downscaling \citep{gonzalez_2025,rampal_2026a}.

The target fields are produced by ALADIN63 RCM \citep{nabat2020modulation} driven by the CNRM-CM5 Global Climate Model (GCM) under CMIP5 \citep{voldoire2013cnrm}. We adopt the RCM emulator configuration, in which the model is trained on the combined historical (1961-1980) and end-of-century (2080-2099) periods and evaluated over the mid-century period (2041-2060), constituting a temporal interpolation between the two training intervals. Hereafter, we refer to the mid-century period as the test period and to the four years held out from training (1967, 1975, 2087, and 2095) as the validation period.

\subsection{Baseline Models}
\label{sub:baselinemodels}
As a baseline for a detailed intercomparison, we use the in-house DeepESD model contributing to the CORDEX-ML-Bench \citep{bano_2022, rampal_2026a}. DeepESD is a simple convolutional model that has been widely applied for statistical downscaling across many domains. Following the implementation in \citet{rampal_2026a}, we train it with the asymmetric (ASYM) loss \citep{doury_2024,gonzalez_2025}, a deterministic loss that weights extreme precipitation values more heavily than a standard MSE loss.

In addition, we train an ablated version of DownViT that shares the same architecture but minimizes the ASYM loss instead of the proposed CRPS-Spectral loss, isolating the contribution of the loss function to the model's performance.

Finally, DownViT is benchmarked with a selection of deterministic and generative methods whose results are reported in the CORDEX-ML-Bench, as described in Section~\ref{sec:benchmark}.

\subsection{Evaluation Metrics}
\label{sub:metrics}

We evaluate the models with a subset of the core metrics included in the CORDEX-ML-Bench \citep{rampal_2026a}, complemented by two standard diagnostics of ensemble calibration \citep{mardani_2025, schillinger_enscale_2025}. Scalar metrics are computed independently at every grid point over the evaluation period (2041--2060, 7305 days). Except for the Root Mean Square Error (RMSE), every scalar metric is expressed as a signed relative bias of a climatological statistic $M$ with respect to the target,

\begin{equation}
    \mathrm{Bias}_M(s) = 100\,\frac{\hat{M}(s) - M(s)}{M(s)} \;(\%),
    \label{eq:relbias}
\end{equation}

where $\hat{M}(s)$ and $M(s)$ are computed from the predicted and reference (RCM) daily series at grid point $s$. Grid points where the reference statistic is zero, and the relative bias is therefore undefined, are excluded. The CORDEX-ML-Bench scores most indices as the RMSE of their climatology. We report the signed bias instead, so that over- and underestimation can be told apart. More specifically, the metrics we take into account in this work are the following:

\begin{itemize}
    \item \textbf{Mean Bias.} Equation~\eqref{eq:relbias} applied to the mean daily precipitation over the evaluation period.

    \item \textbf{R01day bias.} Equation~\eqref{eq:relbias} applied to the frequency of wet days, i.e. the fraction of days with $\mathrm{pr} \geq 1$~mm~day$^{-1}$.

    \item \textbf{SDII bias.} Equation~\eqref{eq:relbias} applied to the Simple Daily Intensity Index \citep{zhang2011indices}, the mean precipitation on wet days (defined as $\mathrm{pr} \geq 1$~mm~day$^{-1}$),
    \begin{equation}
        \mathrm{SDII} = \frac{\sum_{t:\,\mathrm{pr}_t \geq 1} \mathrm{pr}_t}{\sum_{t:\,\mathrm{pr}_t \geq 1} 1},
    \end{equation}
    where the wet days of each series are its own, so that the SDII of a prediction is computed over the days on which that prediction is wet.

    \item \textbf{RMSE.} Root-mean-square error of daily precipitation (mm~day$^{-1}$) at each grid point,
    \begin{equation}
        \mathrm{RMSE}(s) = \sqrt{\frac{1}{N_t}\sum_{t=1}^{N_t}\bigl(\hat{Y}_t(s) - Y_t(s)\bigr)^2},
    \end{equation}
    where $N_t$ is the number of days in the evaluation period.

    \item \textbf{P99 bias.} Equation~\eqref{eq:relbias} applied to the 99th percentile of daily precipitation, computed over all days (wet and dry) of the evaluation period.

    \item \textbf{Rx1day bias.} Equation~\eqref{eq:relbias} applied to Rx1day, the annual maximum one-day precipitation averaged over the 20 years of the evaluation period.

    \item \textbf{Precipitation intensity distribution.} Histogram of daily precipitation pooled over all grid points and days of the evaluation period. It uses 100 fixed bins of 4.5~mm~day$^{-1}$ spanning 0--450~mm~day$^{-1}$, shared by every model and the target, and displays absolute counts on a logarithmic axis. 

    \item \textbf{Spatial power spectral density (PSD).} Two-dimensional Fourier power spectrum $|F(k_x,k_y)|^2$ of each daily field, computed without windowing or detrending, averaged over all days of the evaluation period and then radially averaged. It is shown up to the Nyquist wavenumber $k = 0.5$~cycles per grid cell.

    \item \textbf{Spread--skill relationship.} Following \citet{mardani_2025}, grid point--day samples are grouped into bins of increasing ensemble dispersion. Within each bin, the adjusted ensemble standard deviation $\sqrt{1+1/E}\,\sigma$ is compared with the RMSE of the ensemble mean, where $E$ is the number of ensemble members that we generate during inference. The spread is averaged in space, and the factor $\sqrt{1+1/E}$ corrects for the finite ensemble size \citep{fortin_2014}, so that a perfectly tuned ensemble lies on the $1{:}1$ line. Values below the line indicate under-dispersion.

    \item \textbf{Rank histogram.} For each grid point--day sample, the rank of the target among the $E$ sorted members is computed as the number of members below the target, with ties among members equal to it broken at random. This gives $E+1 = 11$ possible ranks. Counts are reported in absolute terms. A calibrated ensemble produces a flat histogram at $N/11$, where $N$ is the number of pooled samples, whereas a U shape indicates under-dispersion.
\end{itemize}

Deterministic models are scored on their single output field. For the probabilistic models (DownViT, $E = 10$ members), the six scalar metrics are computed on the per-grid-point ensemble mean.

\section{DownViT}
\label{s:downvit}

\begin{figure*}[t]
    \centering
    \includegraphics[width=\textwidth]{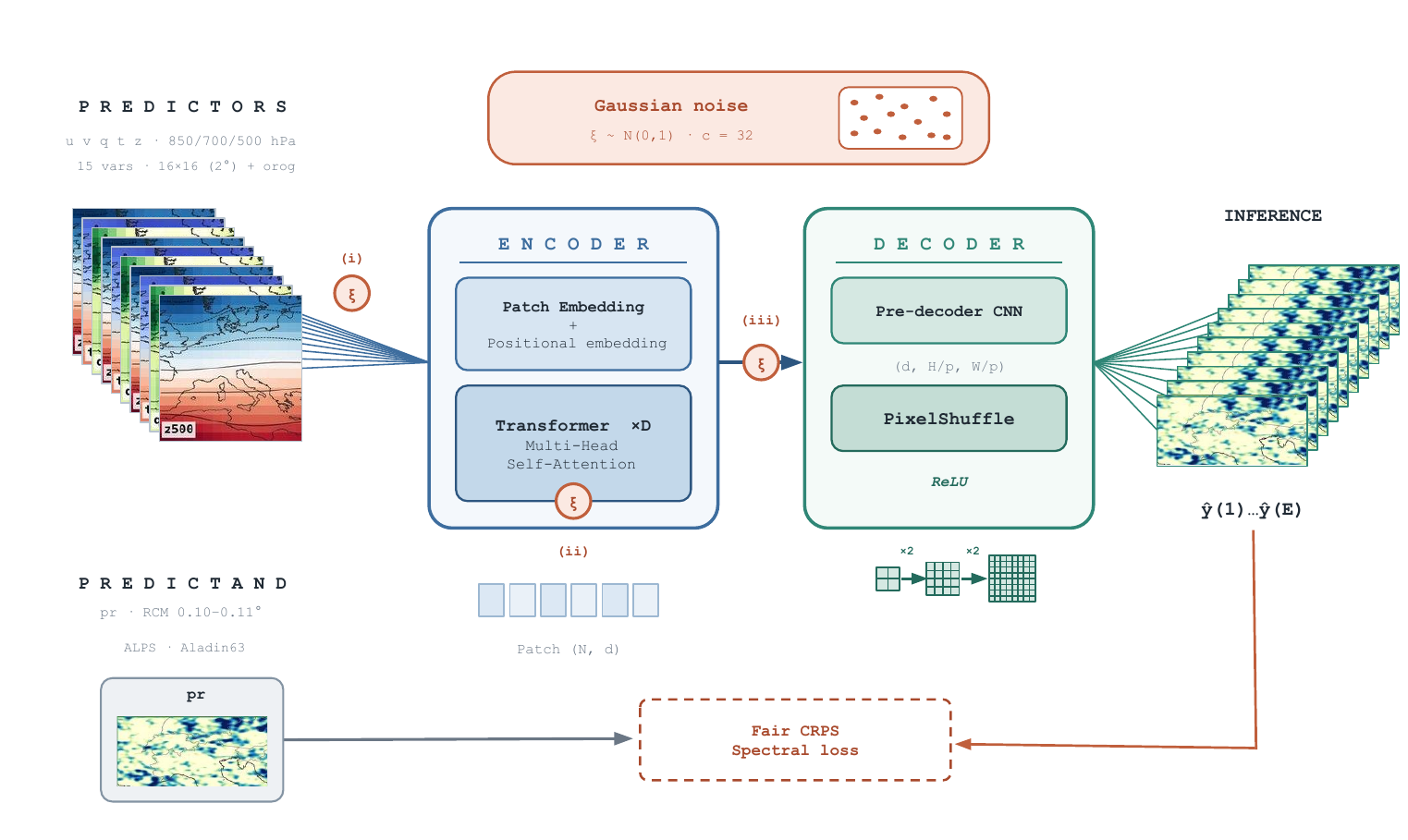}
    \caption{Overview of DownViT. The predictor fields, concatenated with $c=32$ Gaussian noise channels, are embedded into one patch of dimension $d=256$ per grid-point and combined with a learnable positional embedding. The sequence passes through $D$ pre-norm Transformer blocks, each receiving an independent noise realization through a zero-initialized residual projection. The encoder output is reshaped to its 2D layout, concatenated with a third noise realization and refined by a residual convolutional block, and then upsampled to the predictand resolution by a pixel-shuffle decoder followed by a convolutional tail, which outputs the local-scale precipitation field. Because an independent noise realization is drawn at every forward pass, $M$ passes over the same predictors yield $M$ distinct ensemble members (M = 4 in training, E = 10 at inference), evaluated jointly against the target field by the CRPS-Spectral loss.}
    \label{fig:arq}
\end{figure*}

DownViT is a Vision Transformer-based model for statistical downscaling. It follows an encoder-decoder design, with a Vision Transformer (ViT) \citep{dosovitskiy_2020} encoder (Figure~\ref{fig:arq}). The predictor fields, provided as a stack of 2D arrays, are partitioned into non-overlapping $p \times p$ patches, each embedded into a token of dimension $d$ by a convolution with kernel size and stride $p$. We use $p = 1$ and $d = 256$, so this projection reduces to a $1 \times 1$ convolution. However, the patch size can be changed to trade model capacity against cost. A larger $p$ gives fewer tokens and a cheaper model, while a smaller $p$ gives more tokens and, with them, greater capacity to resolve fine spatial detail. For this work, every grid point of the predictor domain becomes one token, obtained by mapping its vector of predictor values to $d$ dimensions with weights shared across the domain. The embedding therefore mixes variables but not locations, and all spatial interactions are left to the self-attention layers of the encoder. Since self-attention is permutation-equivariant, a learnable positional embedding is added to each token before the encoder, allowing the model to exploit the spatial structure of the predictor domain.

Section~\ref{sec:Encoder-Decoder} describes in more detail the encoder-decoder architecture that maps predictors to the predictand resolution, Section~\ref{sec:noise-injection} details how stochasticity is injected into this architecture to generate distinct ensemble members, Section~\ref{sec:loss-function} presents the probabilistic loss function used to train the model end-to-end, and Section~\ref{sec:training} describes the training procedure and the checkpoint selection strategy.

\subsection{Encoder-Decoder Block}
\label{sec:Encoder-Decoder}

After the predictor fields are embedded as a set of tokens and combined with learnable positional embeddings, the sequence is processed by $D = 2$ pre-norm Transformer blocks \citep{vaswani2017attention}. Each block contains a multi-head self-attention layer (2 heads) and a fully connected layer (hidden dimension 1024, GELU activation), both wrapped in residual connections. Because self-attention attends to the full sequence, the representation of every token can incorporate information from the entire predictor domain, at any depth. This encoder plays the same role as the convolutional layers of the DeepESD baseline model, mapping the predictors into a latent representation from which the local-scale field is reconstructed, but under a different inductive bias, favouring long-range dependencies over the local, depth-growing receptive field of convolutions \citep{gonzalez_2024, gonzalez2026pre}.

The encoder output is reshaped back into its 2D layout, passed through a residual convolutional block, and decoded to the predictand resolution by a pixel-shuffle decoder \citep{shi2016real}: the token grid is progressively upsampled by factors of two through convolution and pixel-shuffle stages, and refined by a convolutional tail at the target resolution. 

\subsection{Noise injection}
\label{sec:noise-injection}
DownViT is trained with a probabilistic loss function (see Section~\ref{sec:loss-function}), which requires an ensemble of different members for the same predictors, so the architecture needs a source of stochasticity. We inject noise by concatenating raw Gaussian channels as additional features at three points of the forward pass. More specifically, a noise tensor with $c = 32$ channels and i.i.d.\ standard Gaussian entries, drawn independently at each grid-point, is concatenated along the channel dimension: (i) to the predictor fields before the patch embedding; (ii) to the token representation entering each of the $D$ Transformer blocks, where the concatenated features are projected back to dimension $d$ by a zero-initialized linear layer and the result is added residually to the tokens, so that each block starts training as a standard, noise-free Transformer block and gradually learns to depend on the noise; and (iii) to the token grid before the pre-decoder convolutional block, projected back to $d$ by a $1 \times 1$ convolution. An independent noise realization is sampled at each of these points, so the injected perturbations are mutually independent across injection sites.

Ensemble members thus come from repeated stochastic forward passes of the same network, at no extra parameter cost. Training uses $M = 4$ members per batch, sufficient to estimate the CRPS-Spectral spread term within memory limits, while inference draws $E = 10$ members.

\subsection{Loss Function}
\label{sec:loss-function}

We train DownViT using the \emph{fair} Continuous Ranked Probability Score (CRPS), a univariate proper scoring rule \citep{hersbach2000decomposition} that has previously been employed in DL models for similar tasks \citep{lang_2024,schillinger_enscale_2025,diaconu2026otter}. Given $N$ grid points, $M$ ensemble members $\{x_i^{(m)}\}_{m=1}^{M}$, and predictands $y_i$, the loss function is defined as:

\begin{equation}
\begin{split}
    \mathcal{L}_{\mathrm{CRPS}}
    = \frac{1}{N} \sum_{i=1}^{N}
    \Bigl[\,
        &\frac{1}{M} \sum_{m=1}^{M} \bigl|x_i^{(m)} - y_i\bigr| \\
        &- \frac{1}{2M(M-1)} \sum_{m=1}^{M} \sum_{m'=1}^{M}
          \bigl|x_i^{(m)} - x_i^{(m')}\bigr|
    \,\Bigr],
\end{split}
\label{eq:crps}
\end{equation}

where the first term penalizes the error of each ensemble member with respect to the target, whereas the second term rewards ensemble spread. The fair correction, using $2M(M-1)$ rather than $2M^2$, reduces the dependence on ensemble size, so that the score is optimised only when the members and the target were sampled from the same statistical distribution \citep{lang_2024,ferro_fair_2013,leutbecher_ensemble_2019}. 

The pointwise CRPS, however, depends only on the marginal distribution of the ensemble at each grid point: it is blind to spatial structure, so fields with identical pointwise scores can still differ substantially in their spatial coherence, and members with excess variability at a given scale are not penalized. To address this, following \citet{nordhagen_2025}, we augment the loss with a spectral term. At each training step a real-valued 2-D Fast Fourier Transform (FFT) is applied independently to each ensemble member and to the target, and the fair CRPS \eqref{eq:crps} is recomputed on the resulting Fourier coefficients, where $|\cdot|$ now denotes the complex modulus, so that differences in both amplitude and phase are penalized. Combining the two terms gives:

\begin{equation}
    \mathcal{L} = \mathcal{L}_{\mathrm{CRPS}}
                + \lambda\,\mathcal{L}_{\mathrm{spectral}},
    \label{eq:total_loss}
\end{equation}

where $\lambda$ sets the relative weight of the spectral term. By penalizing errors in the frequency domain, this term encourages the ensemble to reproduce the correct variability at each spatial scale, complementing the pointwise term.

Note that $\lambda$ is not a conventional regularisation strength. The two loss terms are not on comparable scales as the CRPS is in units of precipitation, while the spectral term operates on Fourier amplitudes. With unit weight, the larger of the two terms would dominate the gradients. In practice, $\lambda$ serves mainly to match the scales, so that neither term dominates during back-propagation and the model learns pointwise accuracy and spatial coherence together. Since precipitation regimes differ in intensity and in the spatial scales visible to the FFT, the magnitude of the spectral term, and therefore the appropriate $\lambda$, varies between domains. In our experiments, $\lambda$ ranges from $0.011$ to $0.015$, and within this range model performance is not strongly sensitive to its exact value.

\subsection{Training}
\label{sec:training}

All models, both DownViT and the baselines, are trained on the combined historical and end-of-century periods (Section~\ref{sec:data}), holding out the years $1967$, $1975$, $2087$ and $2095$ for validation, and using early stopping on the validation loss, as is common practice in the DL downscaling literature \citep{bano_2022,rampal_2026a}.

\begin{figure*}[t]
  \centering
  \includegraphics[width=\linewidth]{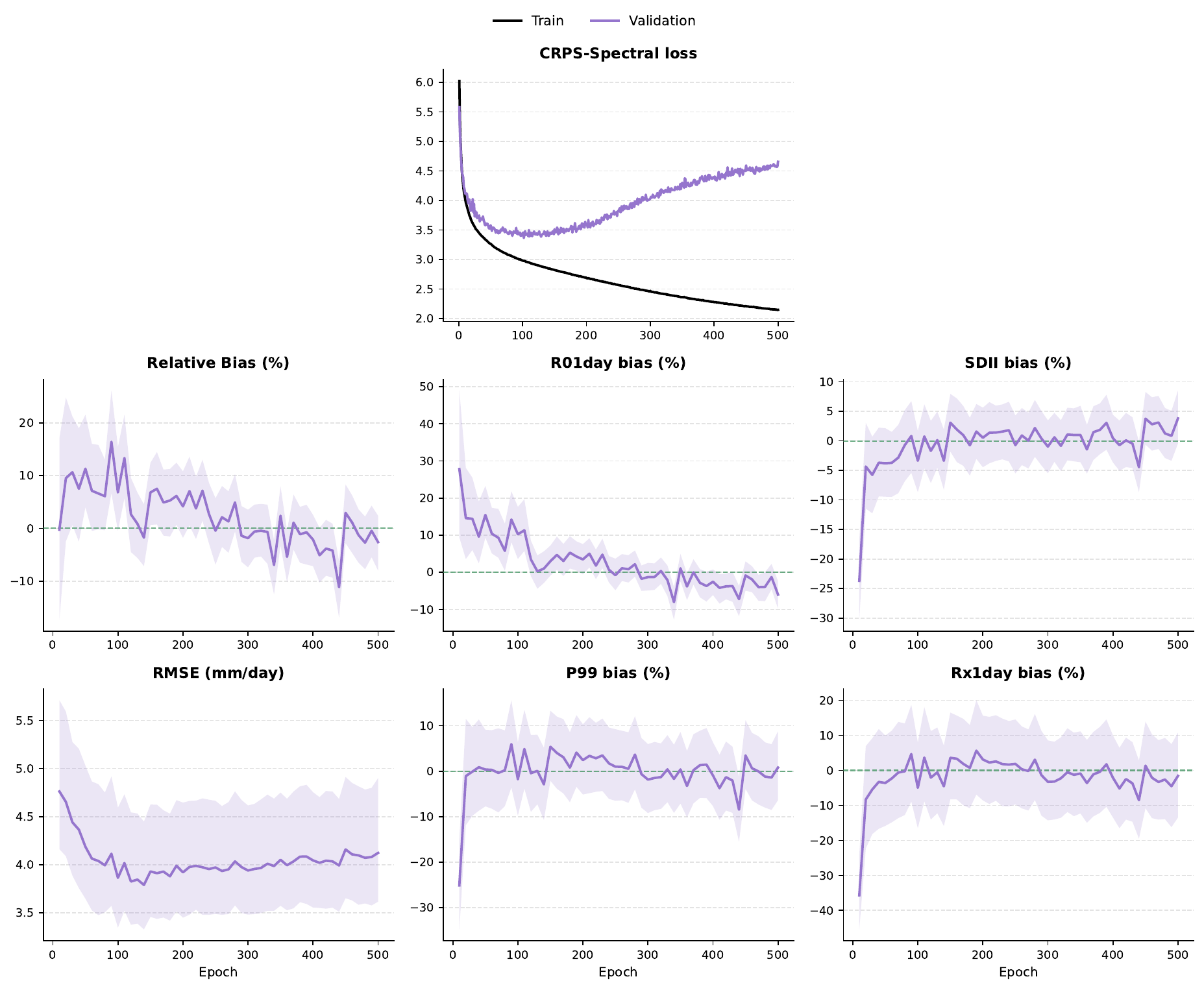}
  \caption{Evaluation metrics as a function of the training epoch with the reference of the loss function. The model is checkpointed every $10$ epochs and each checkpoint is evaluated independently as a $4$-member ensemble on the validation period ($1967$, $1975$, $2087$, $2095$). Lines show the spatial median across grid points of the ensemble mean and bands the interquartile range.}
  \label{fig:train_horizon}
\end{figure*}

For DownViT, however, early stopping on the loss alone is not sufficient, because scalar validation loss implicitly assumes that the precipitation field is learned as a whole, whereas different aspects of the distribution may be acquired at different stages of training, and some may degrade while the loss still improves. Following recent generative downscaling frameworks, which select the training epoch by balancing a set of evaluation metrics rather than taking the minimum of the loss curve \citep{esquivel2026climdit}, we therefore complement early stopping with the monitoring of the evaluation metrics described in Section~\ref{sub:metrics}. To this end, the model is checkpointed every $10$ epochs and each checkpoint is evaluated independently as a $4$-member ensemble on the validation years as we show on Figure~\ref{fig:train_horizon}.

As shown in Figure~\ref{fig:train_horizon}, the validation loss reaches a plateau between approximately epochs $70$ and $200$, and therefore does not single out a clear optimal checkpoint. Within this range, the evaluation metrics reveal a trade-off in which while RMSE has already converged, the extreme indices (P99 and Rx1day) drift steadily downwards with further training, progressively eroding the tail. We therefore select epoch $130$, which jointly minimises RMSE and the biases in the extremes. 

\section{Results}
\label{sec:results}

This section compares DownViT with established downscaling baselines on standard evaluation metrics (Section~\ref{sec:mainfindings}). It then assesses the statistical calibration of the resulting ensemble (Section~\ref{sec:calibration}) and compares the models with those evaluated in CORDEX-ML-Bench \citep{rampal_2026a} (Section~\ref{sec:benchmark}).

\subsection{Overall Model Performance}
\label{sec:mainfindings}

We first compare DownViT against the baseline downscaling methods introduced in Section~\ref{sub:baselinemodels}. All results in this section are reported for the mid-century period (2041--2060) under perfect RCM predictors.

\begin{figure*}[t]
    \centering
    \includegraphics[width=\textwidth]{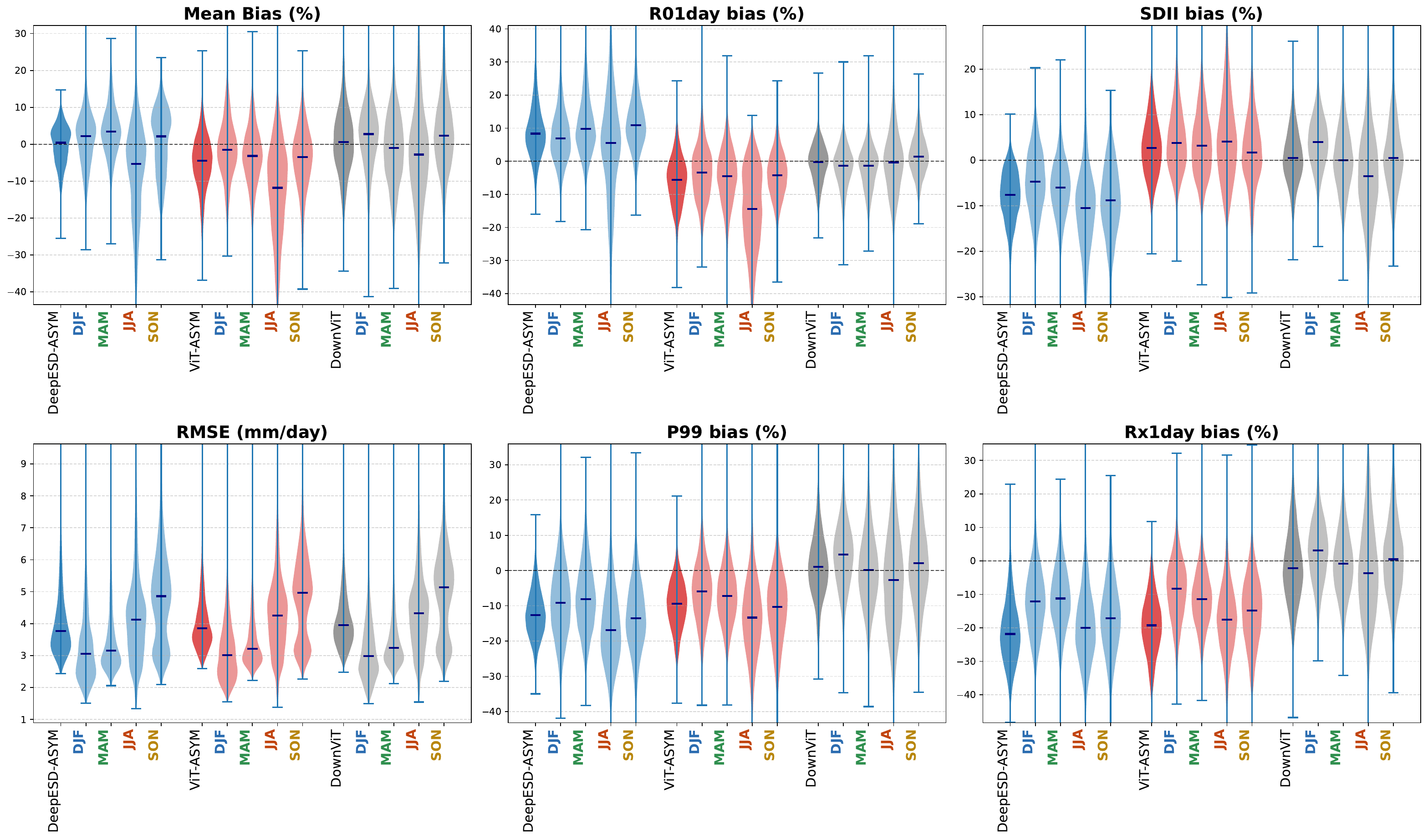}
    \caption{Distribution of the six core evaluation metrics per model, for the whole test period and for each season (DJF, MAM, JJA, SON). Each violin shows the spatial distribution of the metric across grid points. The line inside each violin marks the median and the dashed line  the no-bias reference. DownViT is scored from its ensemble mean.}
    \label{fig:AlpesViolins}
\end{figure*}

Figure~\ref{fig:AlpesViolins} summarizes the aggregate performance of the models through six metrics computed independently at every grid point over the test period, and displayed as distributions across the domain rather than as domain averages, so that spatial heterogeneity in skill remains visible. The metrics span four complementary aspects of the precipitation distribution: mean state (relative bias and RMSE), occurrence (R01day), wet-day intensity (SDII), and the upper tail (the 99th percentile and the annual maximum daily accumulation, Rx1day). All metrics except RMSE are expressed as relative biases with respect to the target, so the reference value is zero in all panels. For each model, the first violin corresponds to the whole test period, followed by the same metric recomputed on the days belonging to each of the four standard seasons (DJF, MAM, JJA, SON). This allows us to distinguish a model that performs consistently throughout the year from one whose errors cancel between contrasting precipitation regimes. The deterministic models are scored from their single output field and DownViT from its per-grid-point ensemble mean over $E=10$ members.

The top row of Figure~\ref{fig:AlpesViolins} shows that a centered bias in the mean is not, by itself, evidence of a well reproduced precipitation field. To a good approximation the mean accumulation factorizes into the frequency of wet days and the mean wet-day intensity, so a relative bias close to zero can arise either because both factors are individually unbiased or because errors of opposite sign in R01day and SDII cancel each other. DeepESD-ASYM corresponds to the second case, its bias distribution is centered near zero, but this results from an overestimation of wet-day frequency combined with an underestimation of wet-day intensity, the expected signature of a deterministic regression that distributes the accumulation over too many days with too little intensity in each. Replacing the convolutional structure by the proposed architecture under the same objective (ViT-ASYM) brings both indices closer to zero, which indicates that part of the frequency, intensity trade-off is attributable to the architecture rather than to the loss. The residual errors, however, are no longer of comparable magnitude, so they no longer cancel and the mean bias is left visibly off-centre. DownViT is the only model for which the three indices of the top row are simultaneously close to zero: the ensemble mean is essentially unbiased in R01day ($\approx 0\%$) and SDII ($\approx +2\%$), and the mean bias is centered as a consequence of both factors being correct rather than of a compensation between them.

The bottom row shows that this is achieved at a very limited cost in day-to-day accuracy. The median RMSE is comparable across the three models ($\approx 3.8$--$4.0$~mm/day), with DownViT only marginally above the deterministic baselines. In contrast, the upper tail clearly separates the models. Both ASYM models underestimate the extremes, with median biases of $\approx -10$ to $-13\%$ in P99 and $\approx -20\%$ in Rx1day, whereas DownViT reproduces both indices with median biases within $\pm 2\%$. A slightly larger day-to-day error therefore buys a markedly more faithful representation of frequency, intensity and extremes.

The seasonal stratification shows that this behavior is not an artifact of averaging over contrasting regimes. The relative ordering of the models is preserved in every season, but the size of the gap is not. In winter (DJF) and spring (MAM), when precipitation is largely stratiform and strongly constrained by the large-scale flow, the deterministic models are closer to the target, particularly in the extreme indices. When little fine-scale structure has to be generated by the model, a deterministic regression on the large-scale predictors is close to sufficient, and the penalty for regressing towards the conditional mean is correspondingly small. The situation changes in summer (JJA) and autumn (SON), when precipitation is dominated by localized convective and intense events that the predictors do not resolve. In these seasons the errors of the ASYM models grow substantially. DownViT, in contrast, keeps the median bias of every index close to zero, although its spatial spread widens in JJA, indicating larger local errors around an unbiased median. RMSE increases for all models in JJA and SON by a similar amount, reflecting the lower predictability of these regimes rather than a model-specific deficiency. 

\begin{figure*}[t]
    \centering
    \includegraphics[width=\textwidth]{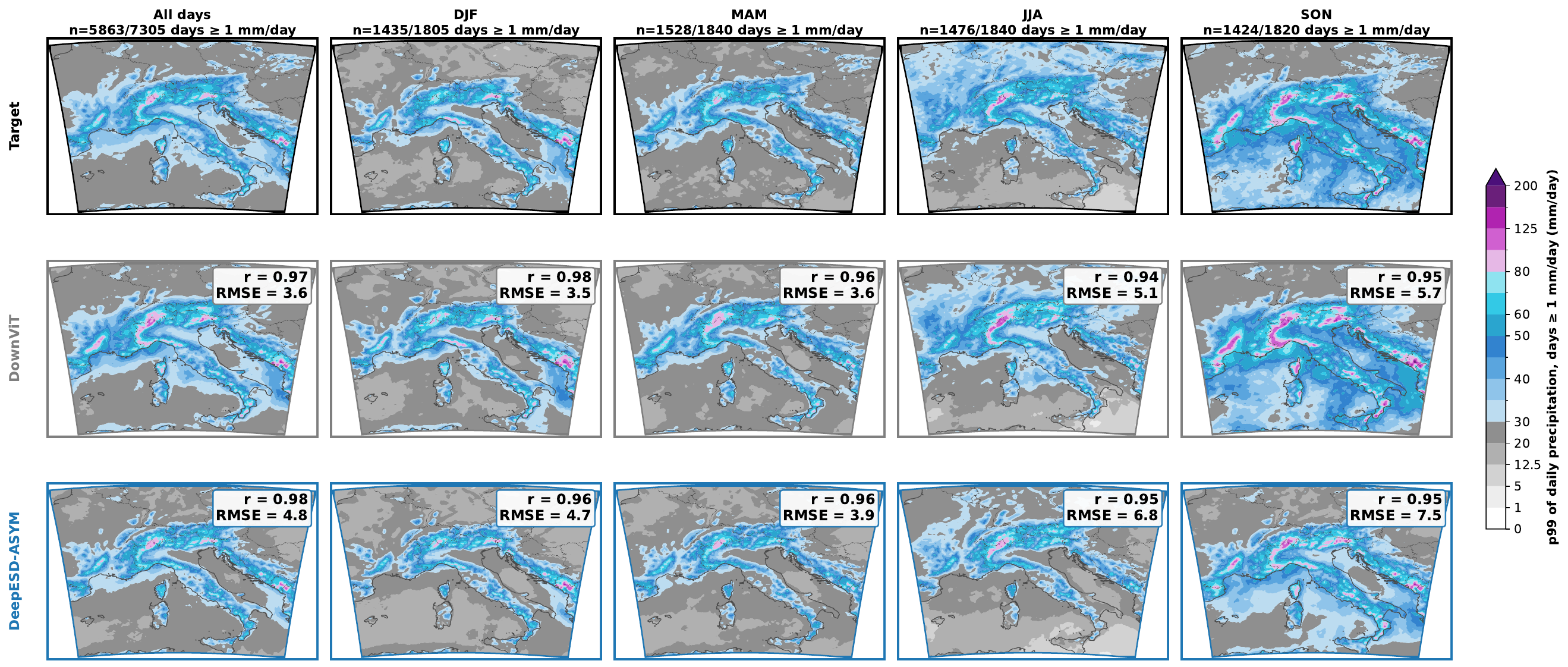}
    \caption{Per-gridpoint 99th percentile of daily precipitation on wet days (days whose target mean over the domain is $\geq 1$ mm/day), over the Alpine test set (2041–2060). The first column pools all wet days of the record; the remaining columns are the meteorological seasons (DJF, MAM, JJA, SON), with the number of wet days given above each column. Rows are the target, DownViT and DeepESD-ASYM. Each model panel reports the spatial (pattern) Pearson correlation r between its map and the Target map, and the RMSE (mm/day) between the two maps, computed gridpoint by gridpoint and averaged over the whole domain; r measures agreement in spatial structure, the RMSE also accounts for amplitude. Of the baselines, only DeepESD-ASYM is shown, because it is the reference most widely used in the downscaling literature.}
    \label{fig:AlpesSeasons99}
\end{figure*}

Figure~\ref{fig:AlpesSeasons99} provides a visual example of these seasonal differences while retaining the spatial information, by mapping the seasonal 99th percentile of daily precipitation at every grid point for the target, DownViT and DeepESD-ASYM. This allows us to assess not only whether the magnitude of the error depends on the season, but also whether its geographical organization does. 

The relative ordering of the models is therefore preserved throughout the year, but the size of the gap scales with the fraction of the signal that must be generated rather than inherited from the predictors. This is a stronger statement than the aggregate results, since it shows that the balance struck by DownViT is not an artifact of averaging over contrasting regimes but is maintained in each of them, both in magnitude and in its geographical organization, and that its advantage over the deterministic baseline is concentrated precisely where the downscaling problem is hardest.

\begin{figure*}[t]
  \centering
  \begin{minipage}[t]{0.49\textwidth}
    \centering
    {\small (a)}\\
    \includegraphics[width=\textwidth]{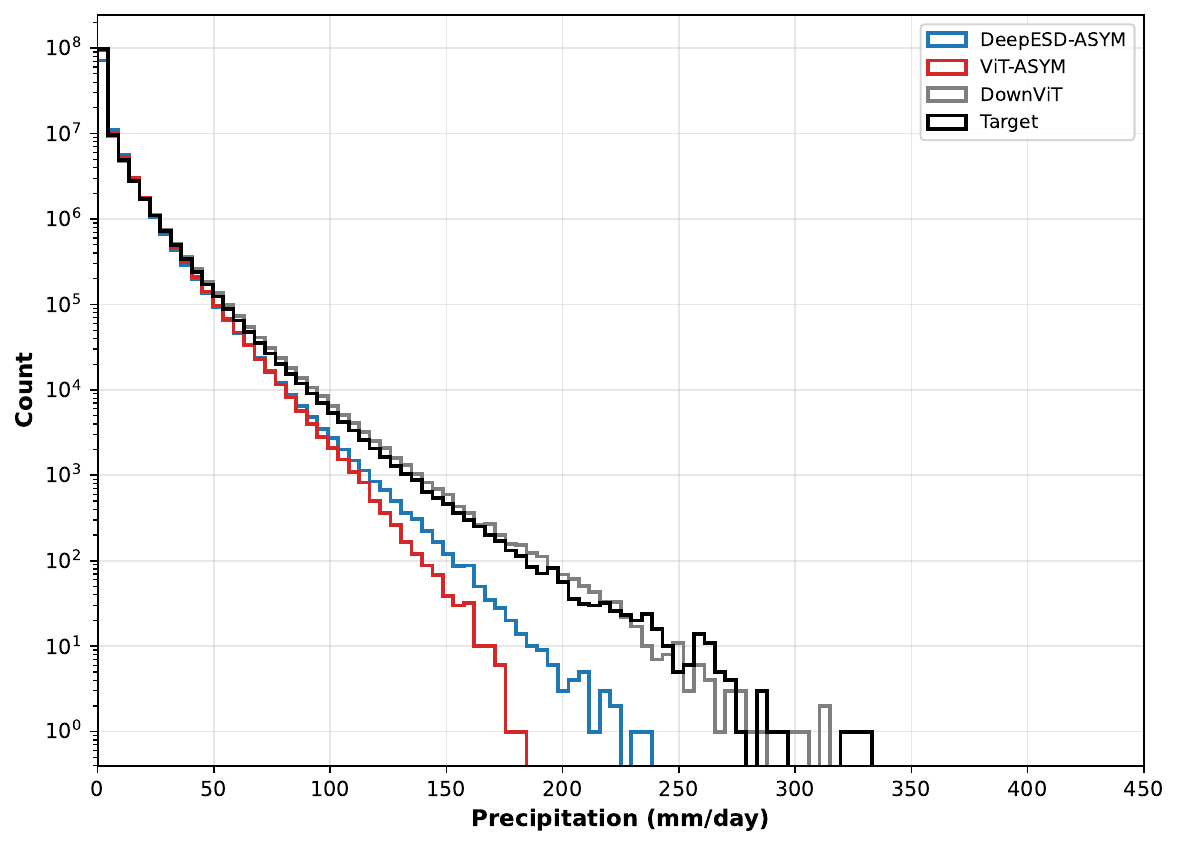}
  \end{minipage}\hfill
  \begin{minipage}[t]{0.49\textwidth}
    \centering
    {\small (b)}\\
    \includegraphics[width=\textwidth]{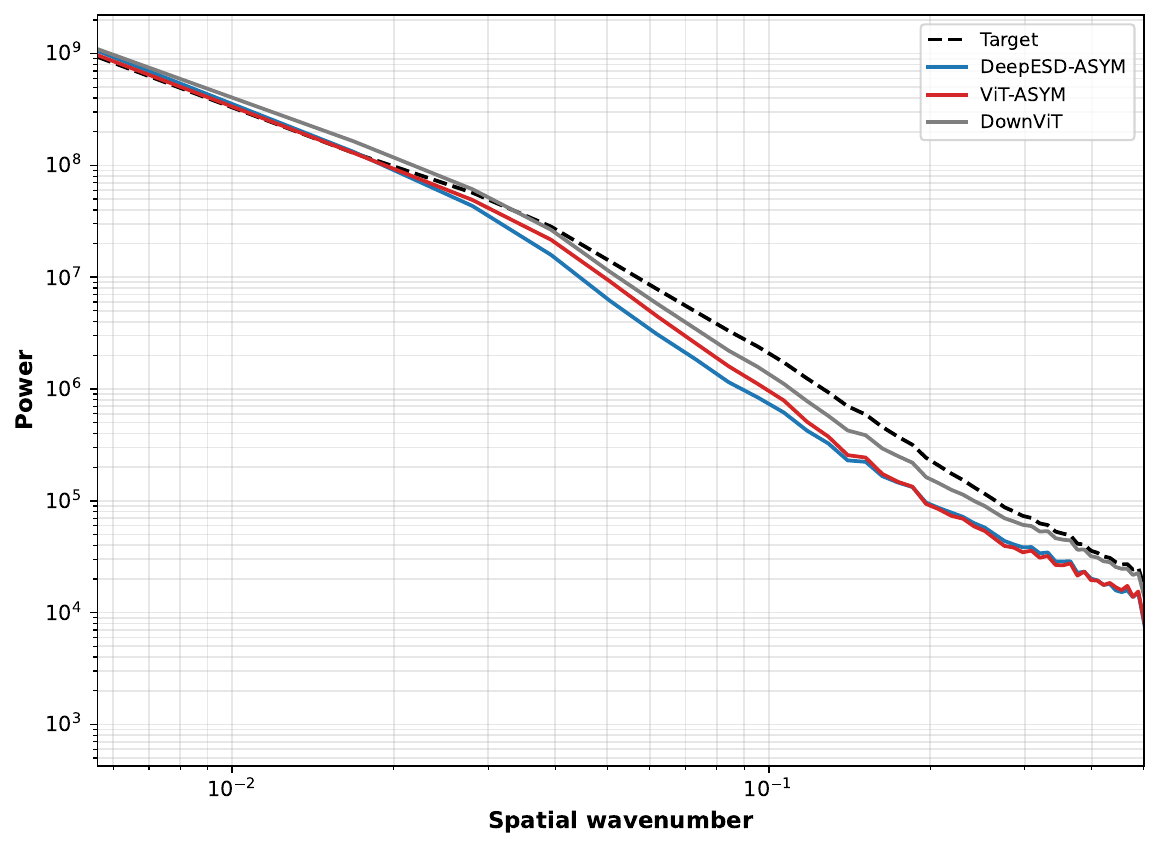}
  \end{minipage}
  \caption{Intensity distribution and spatial power spectral density over the Alpine test set, for the models and the target. (a) Count of daily precipitation pooled over all grid points and test days, on a logarithmic count axis with common fixed bins (target in solid black). (b) Radially averaged spatial power spectral density averaged over all test days.}
  \label{fig:AlpesDistPSD}
\end{figure*}

As reproducing the amount of extreme precipitation and placing it correctly in space are two distinct requirements, we therefore examine the two properties jointly through the intensity distribution (Fig.~\ref{fig:AlpesDistPSD}a) and the spatial power spectral density (Fig.~\ref{fig:AlpesDistPSD}b). Both diagnostics are evaluated on the ensemble mean.

The intensity distribution (Fig.~\ref{fig:AlpesDistPSD}a) shows that all models are broadly comparable over the bulk of the distribution, dominated by light and moderate precipitation, while the differences become apparent above $\sim 50$~mm/day. The two models trained with the ASYM loss fall short of the target, truncating the upper tail with essentially no intensities beyond $\sim 175$~mm/day for ViT-ASYM and $\sim 230$~mm/day for DeepESD-ASYM, well below the maximum of the target ($\sim 330$~mm/day). In contrast, DownViT follows the target closely into the tail, reaching realistic maxima without either damping or inflating the extremes.

The power spectral density (Fig.~\ref{fig:AlpesDistPSD}b) reproduces the same ordering, now in terms of spatial scale rather than intensity. All models agree at large and intermediate scales, where the field is largely inherited from the predictors, and diverge at high wavenumbers, where fine-scale structure must be generated by the model. The ASYM models fall below the target at the finest scales, the spectral signature of the overly smooth fields produced by a pointwise loss. DownViT, in contrast, tracks the target spectrum most closely across the whole range of scales, indicating that the model recovers fine-scale variance in the right amount and with the right spatial correlation. The two diagnostics are therefore consistent as the same model that reproduces the target frequency of intense events also places the associated variance at the correct spatial scales.

\subsection{Ensemble Calibration}
\label{sec:calibration}

In this section we assess the calibration of the ensembles generated by DownViT, analysing whether ensemble members adequately capture the target values, and whether the ensemble spread is quantitatively consistent with the prediction errors.

Calibration is commonly assessed using spread-skill diagrams and rank histograms \citep{mardani_2025}. 
Both diagnostics are computed for DownViT using the $E=10$ members generated at inference (sensitivity tests with different ensemble sizes showed no significant changes in the spread--skill relationship). The spread--skill relationship compares, in bins of increasing dispersion, the ensemble standard deviation against the RMSE of the ensemble mean. The rank histogram counts, over all pooled samples, the rank of the target among the sorted members, giving $E+1=11$ possible positions. Counts are reported in absolute terms rather than as relative frequencies so that the sample size of each panel remains readable. Both diagnostics are restricted to samples in which precipitation is actually observed at grid-box level. 
 
\begin{figure*}[t]
    \centering
    \includegraphics[width=\textwidth]{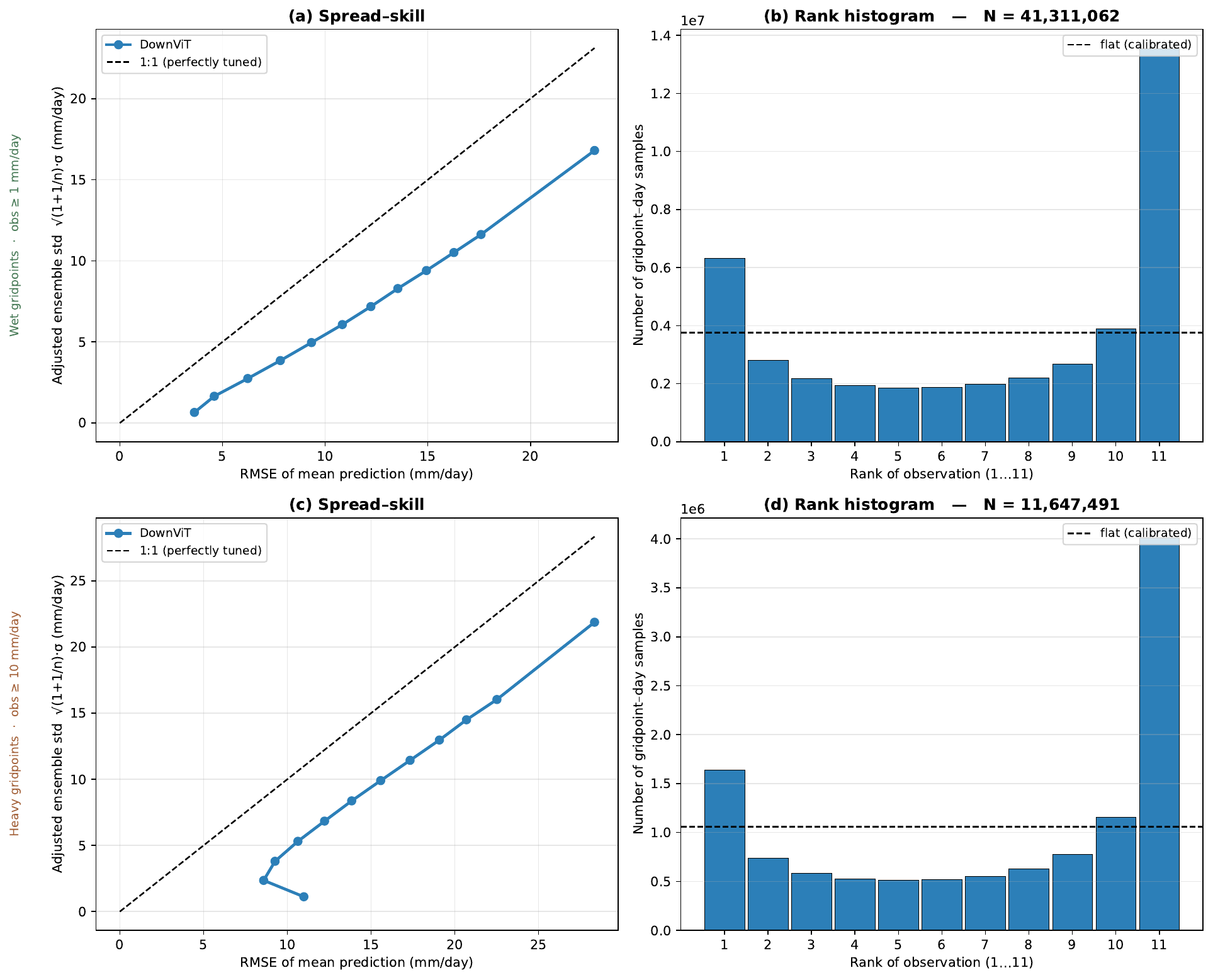}
    \caption{Ensemble calibration of DownViT over the Alpine test set, for the $E=10$ inference members. Columns: (left) binned spread--skill relationship between the adjusted ensemble standard deviation $\sqrt{1+1/E}\,\sigma$ and the RMSE of the ensemble mean, with the $1{:}1$ perfectly tuned reference; (right) rank histogram of the target among the sorted members, in absolute counts of grid point--day samples, with the dashed flat reference at $N/11$. Rows: (a,~b) wet grid point--days, $\mathrm{obs}\geq 1$~mm/day; (c,~d) heavy grid point--days, $\mathrm{obs}\geq 10$~mm/day. The pooled sample count is given in each histogram title.}
    \label{fig:AlpesCalib}
\end{figure*}

Figure~\ref{fig:AlpesCalib} presents the two diagnostics for both all wet days ($\mathrm{obs}\geq 1$~mm/day; upper panels), and heavy precipitation days  ($\mathrm{obs}\geq 10$~mm/day; lower panels), allowing us to assess whether calibration remains consistent across  precipitation regimes. In the spread--skill diagrams (left column) the binned curve remains consistently below the $1{:}1$ diagonal line. The ensemble spread increases with the error of the ensemble mean and therefore provides useful information about uncertainty. However, its magnitude is smaller than that required for a well-calibrated ensemble, indicating underdispersion. Similarly, the rank histograms for both precipitation regimes exhibit a U-shaped pattern, with roughly half of the pooled samples falling within the ensemble range and the remainder concentrated in the outermost bins, either below or above that range. This provides further evidence of ensemble underdispersion across precipitation regimes. 

Overall, the similarity of the spread--skill relationships and rank histograms obtained for wet and heavy-precipitation days indicates that underdispersion is a systematic property of the ensemble rather than a deficiency specific to heavy precipitation. Nevertheless, the ensemble range captures over 50\% of the target, and the spread consistently tracks variations in prediction uncertainty across precipitation intensities.

\begin{figure*}[t]
    \centering
    \includegraphics[width=\textwidth]{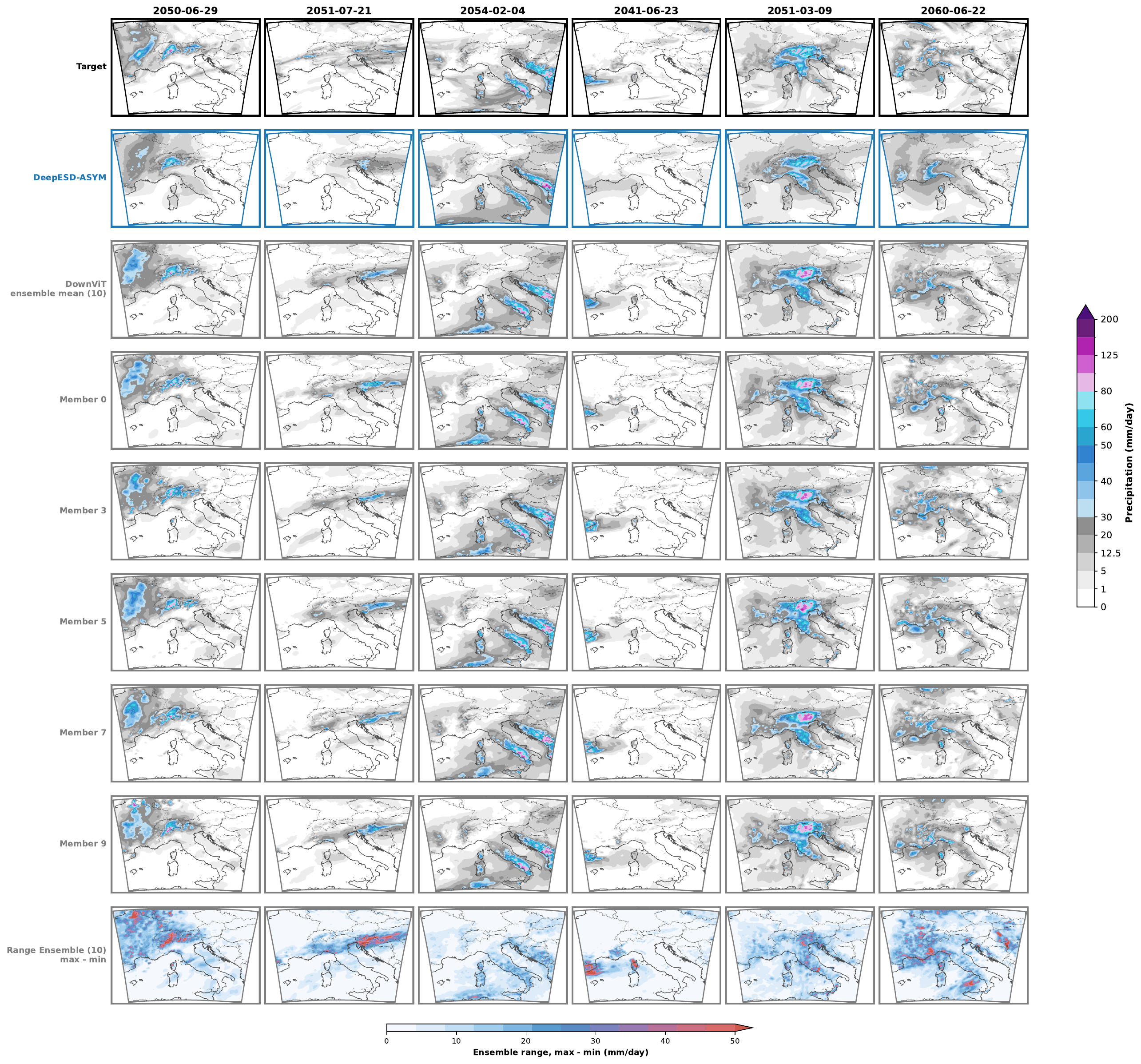}
    \caption{Individual DownViT realizations on six selected days of the Alpine test set. Columns are days; rows are, from top to bottom, the target, the deterministic DeepESD-ASYM prediction, the DownViT ensemble mean over all $E=10$ members, and five individual DownViT members, and the per-gridpoint standard deviation across all $E=10$ members. The first eight rows share the discrete precipitation scale (right colour bar); the last row has its own continuous blue-to-light-red scale (bottom colour bar, 0--50~mm/day).}
    \label{fig:AlpesMembers}
\end{figure*}

To illustrate the spatial behaviour of the ensemble, Figure~\ref{fig:AlpesMembers} presents individual realizations on six selected days. These cases include both well and poorly bracketed days of the target and are therefore intended to illustrate contrasting ensemble behaviours. Each column corresponds to one day. The rows show  the three reference fields: the target, the deterministic DeepESD-ASYM baseline, and the DownViT ensemble mean computed over all $E=10$ members. The remaining rows show five individual members, which provide a representative view of the ensemble dispersion.

Three features are common to the six cases. First, DeepESD-ASYM systematically attenuates the maximum precipitation, whereas the DownViT realizations retain intensities comparable to the target ones. Second, the DownViT ensemble mean remains close to the target despite being an average over ten realizations, which is only possible if the members agree on the location and the general organization of the precipitation and differ in its details. Third, and most relevant to the calibration deficit, the dispersion among the members is not distributed uniformly over the domain: it is negligible wherever precipitation is absent and concentrates on the precipitating structures themselves, so that the spread field resembles a map of the error rather than an added noise field. The dispersion generated by the model is thus small in absolute terms but placed where the prediction is poorly constrained by the predictors, and it is what allows individual members to resolve intensity peaks that an average would smooth away.

The individual cases make explicit the different ways in which this mechanism operates. On 2050-06-29 the target precipitation is organized around a maximum whose exact position is poorly determined by the large-scale predictors, the members place it at slightly different locations around that position, so that the ensemble mean reproduces the target structure more faithfully than the deterministic prediction, which resolves the ambiguity by smoothing it away. 2051-07-21 is a day of weak and widely distributed precipitation, an intensity range in which the attenuation of the deterministic model is severe enough to reduce the field to essentially zero, whereas the DownViT members recover the light precipitation and its spatial extent. 2054-02-04 is a characteristic Alpine configuration, with a southwesterly flow impinging on the orography and precipitating on ascent; here the structure is largely dictated by the interaction between the large-scale flow and the topography, both models reproduce it correctly, and the dispersion among members is correspondingly small, the same regime dependence found season by season in Section~\ref{sec:mainfindings}, where the deterministic baseline was closest to the target when little had to be generated. 2041-06-23 is the opposite case: a single intense and strongly localized precipitation core, which DeepESD-ASYM misses altogether and which the DownViT members recover, approaching the target intensity.

The two remaining columns are the informative failures. On 2051-03-09, all members correctly locate the precipitation system but overestimate its intensity, producing large yet spatially coherent dispersion and placing the target near an extreme of the rank histogram. On 2060-06-22, the members reproduce the distribution of scattered convective cores but differ substantially in intensity, making the ensemble mean closer to the target than most individual members. In both cases, member disagreement primarily concerns the amplitude of correctly located features, showing that the ensemble spread captures uncertainty unresolved by the large-scale predictors rather than spatial noise.

\begin{figure*}[t]
    \centering
    \includegraphics[width=\textwidth]{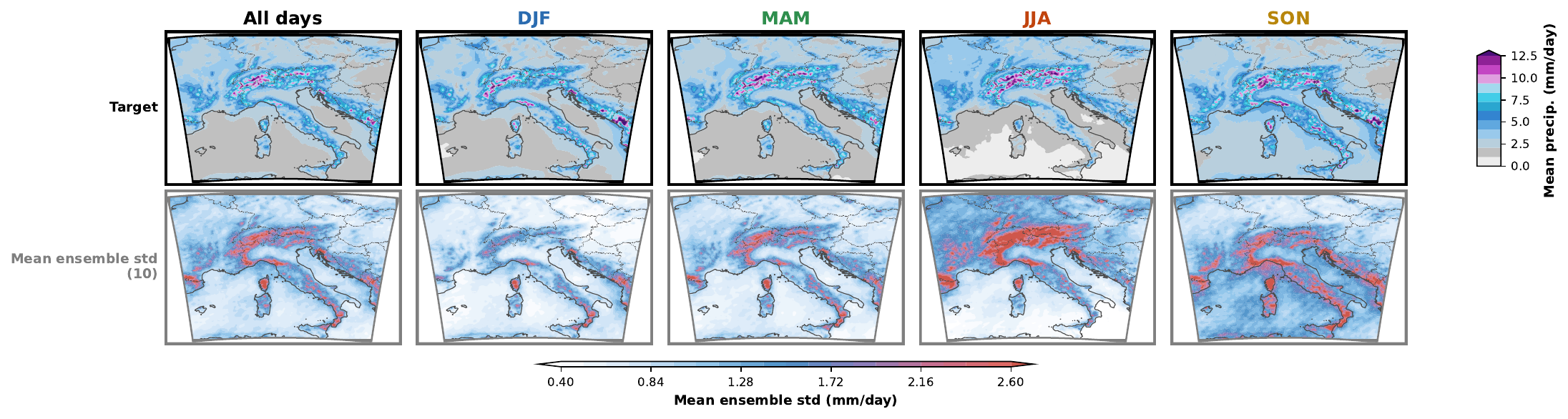}
    \caption{Seasonal climatology and ensemble spread over the test period. Columns are the seasons. Rows are, from top to bottom, the mean daily precipitation of the target and the daily-mean of the per-grid-point standard deviation across all $E=10$ DownViT members, shown on its own blue-to-light-red scale.}
    \label{fig:AlpesSpreadSeason}
\end{figure*}

These examples suggest that ensemble spread has a physical interpretation, partly reflecting the extent to which large-scale predictors constrain precipitation. To investigate this relationship, Figure~\ref{fig:AlpesSpreadSeason} compares seasonal climatologies characterized by different precipitation regimes, with stronger large-scale control in winter and weaker constraints in summer and autumn, where convection plays a greater role. The first rows present the target and the second row shows that the climatological spread closely follows the spatial pattern of precipitation itself, with the largest values over the orographic maxima, where precipitation is most abundant and intense, and smaller values over the drier areas. 

Moreover, its magnitude follows the regime dependence found in Section~\ref{sec:mainfindings}: the spread is smallest in winter (DJF), when precipitation is largely constrained by the interaction between the large-scale flow and the orography, and largest in summer (JJA) and autumn (SON), when intense and localized events that the predictors do not resolve dominate the accumulation. DownViT therefore generates more uncertainty precisely where and when the deterministic baseline shows the largest errors, consistent with a spread that reflects the predictability of the precipitation regime rather than a uniform noise level.

\subsection{CORDEX-ML-Bench Evaluation}
\label{sec:benchmark}

Finally, in order to benchmark DownViT with other state-of-the art deterministic and generative approaches, we followed the CORDEX-ML-Bench experimental protocol for the Alps region and compared the results of DownViT with a selection of contributing methods reported in \citet{rampal_2026a} (figure S15, Supplementary material), including an early version of the model. In this old version, stochasticity was introduced only through Conditional Layer Normalization \citep{chen2021adaspeech}, applied in the transformer blocks. This approach was found to be susceptible to a failure mode in which the network learned to disregard the injected noise. In the current version, noise is therefore injected at every layer of the network, which mitigates this issue. The decoder was also revised. Previously, each encoder output token was decoded independently by a shared fully connected layer. Although effective, this design frequently produced artifacts at patch boundaries, since the decoding of neighboring patches was not coordinated. For this reason, the current model employs a fully convolutional decoder. 

\begin{figure*}[t]
    \centering
    \includegraphics[width=\textwidth]{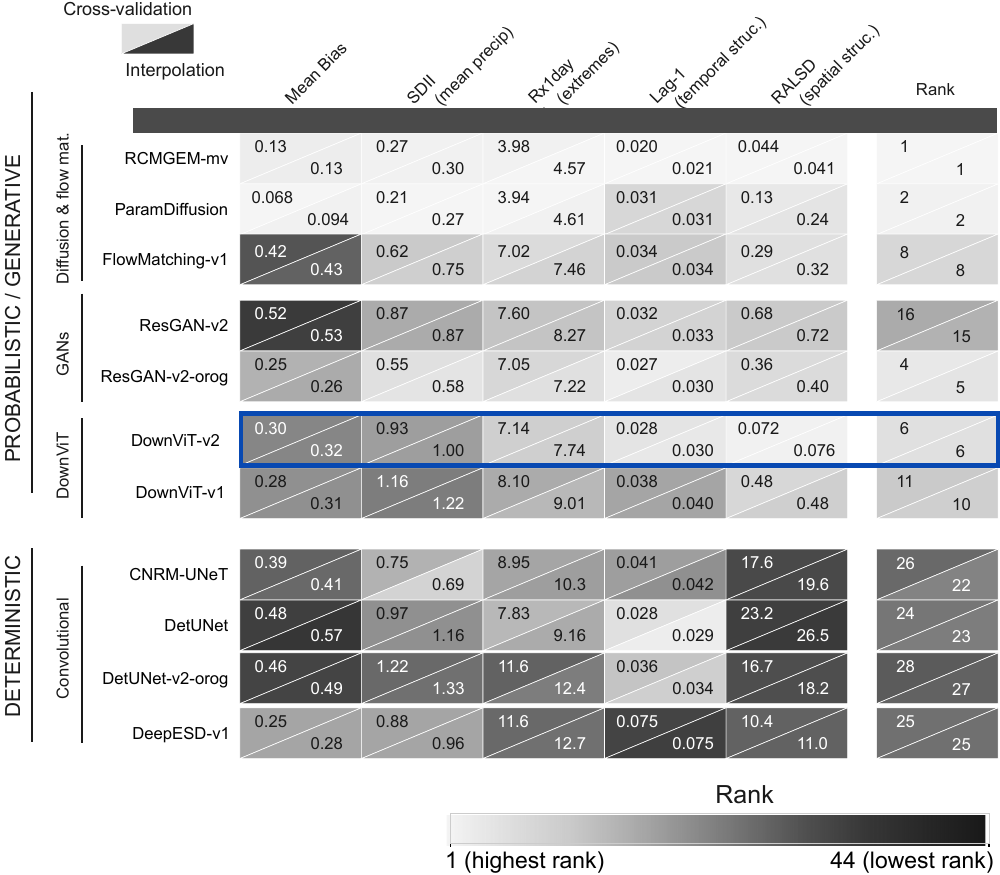}
    \caption{Performance scorecard comparing probabilistic/generative and deterministic downscaling methods. The columns report mean bias, the Simple Daily Intensity Index (SDII; mean precipitation), Rx1day (extremes), lag-1 autocorrelation (temporal structure), and the Radially-averaged Log Spectral Distance (RALSD; spatial structure). Each diagonally divided cell shows the cross-validation result (1981-2010) in the upper-left triangle and the interpolation result (2041-2060) in the lower-right triangle. Background shading indicates the relative rank across all benchmarked methods, ranging from 1 (light; highest rank) to 44 (dark; lowest rank). Overall ranks are shown in the final column. Methods are grouped by model family, and DownViT-v2 is highlighted by the blue outline.}
    \label{fig:bench}
\end{figure*}

Figure~\ref{fig:bench} shows a scorecard comparing DownViT with a selection of probabilistic/generative and deterministic downscaling methods, evaluated within the CORDEX-ML-Bench. The methods are organised by model family and include representatives from diffusion and flow matching approaches, Generative Adversarial Networks (GANs), and deterministic convolutional architectures. These methods are compared with the DownViT method introduced in this study (DownViT-v2), as well as with an early version that contributed to CORDEX-ML-Bench (DownViT-v1).

DownViT-v2 achieves an overall rank of 6 in both the cross-validation and interpolation periods (note that the scoreboard shows a selection of methods and therefore some ranks are not included in the table). Among the methods displayed, it ranks below RCMGEM-mv, ParamDiffusion, and ResGAN-v2-orog, but above FlowMatching-v1, ResGAN-v2, DownViT-v1, and all the deterministic convolutional models. Its unchanged overall rank across the two evaluation periods indicates stable relative performance under interpolation. The individual metrics also exhibit only moderate changes between the two periods: mean bias increases from 0.30 to 0.32, SDII from 0.93 to 1.00, Rx1day from 7.14 to 7.74, lag-1 autocorrelation from 0.028 to 0.030, and RALSD from 0.072 to 0.076.

The comparison between the two DownViT versions demonstrates the benefit of the developments introduced in DownViT-v2. Although its mean bias is slightly larger than that of DownViT-v1, the new version improves all the other diagnostics. In cross-validation, SDII decreases from 1.16 to 0.93, Rx1day from 8.10 to 7.14, and the lag-1 error from 0.038 to 0.028. The largest improvement occurs for spatial structure, with RALSD decreasing from 0.48 to 0.072. Similar improvements are maintained during interpolation, raising the overall rank from 11 to 6 in cross-validation and from 10 to 6 in interpolation.

DownViT-v2 is competitive with the more complex generative approaches. Although the best diffusion-based methods obtain lower errors for mean precipitation and extremes, DownViT-v2 performs particularly well for temporal and spatial structure. Among the displayed methods, its RALSD is surpassed only by RCMGEM-mv. Overall, these results show that, despite its relative simplicity, DownViT achieves a favorable balance across precipitation intensity, extremes, temporal dependence, and spatial coherence, with performance comparable to that of substantially more complex generative architectures.

\section{Discussion and Conclusions}  
\label{sec:discussion}

In this work we have presented DownViT, a Vision Transformer trained with a CRPS-Spectral loss that generates ensembles of high-resolution precipitation fields, each member being obtained from a single forward pass. Despite its simplicity, DownViT reproduces the precipitation distribution more faithfully than its deterministic counterparts over the mid-century period. Its ensemble mean is essentially unbiased in both wet-day frequency and wet-day intensity, so that the centred mean bias results from both factors being correct rather than from the compensation of opposite errors found, for instance, for DeepESD-ASYM (Section~\ref{sec:mainfindings}). This is achieved with an RMSE only marginally higher than that of the deterministic baselines, while the upper tail of the intensity distribution and the fine-scale part of the spectrum remain close to the target where the ASYM models fall short (Figures~\ref{fig:AlpesViolins}--\ref{fig:AlpesDistPSD}). The advantage is largest in summer and autumn, when the conditioning from the large-scale predictors is smaller and the stochastic component of the model becomes more relevant. Within the CORDEX-ML-Bench, DownViT-v2 ranks above FlowMatching-v1, ResGAN-v2 and all the deterministic convolutional models, and below RCMGEM-mv, ParamDiffusion and ResGAN-v2-orog, performing particularly well for temporal and spatial structure (Figure~\ref{fig:bench}).

This performance is obtained at a moderate computational cost. The comparison with the other generative models is only approximate, since the times reported for the RCM emulator experiment in Supplementary Table~S1 of \citet{rampal_2026a} were obtained on different GPUs from ours, with inference given per simulated year and per ensemble member. According to that table, RCMGEM-mv requires about 30~h of training on one A100 and about 30~min (1800~s) of sampling per year and member, and ParamDiffusion about 2~h of training and about 4~min (243~s) per year and member on the same hardware. FlowMatching-v1 trains in about 45~min on one H100 and samples in about 35~s per year and member, whereas ResGAN requires 8--24~h of training on one A100 but samples in about 1~s per year and member. On one H200, DownViT trains in about 2~h and runs in about 5~s per simulated year and 10 members.

These differences matter most at inference, since an RCM emulator is meant to be applied repeatedly over many GCMs, scenarios and members. Diffusion sampling at several minutes per simulated year and member makes such repetition expensive, whereas DownViT generates each member in a single forward pass. FlowMatching-v1 trains faster than DownViT, but its sampling time remains well above ours and it ranks below DownViT-v2 in the benchmark. ResGAN, in contrast, samples faster but requires considerably longer training, and only its ResGAN-v2-orog variant ranks above DownViT-v2. Moreover, adversarial training is harder to monitor, since the generator and the discriminator are optimised against each other and unregularised adversarial training does not always converge \citep{goodfellow_gan_2014,mescheder_2018}.

A further practical advantage of DownViT is the small number of choices that control its generative behaviour. With the architecture fixed, the main hyperparameter is the spectral weight $\lambda$ in Equation~\eqref{eq:total_loss}, which serves mainly to match the scales of the grid-point and spectral terms, and within the range explored ($0.011$--$0.015$) performance is not strongly sensitive to its exact value (Section~\ref{sec:loss-function}). The remaining decision is the training epoch, which we select from the evaluation metrics rather than from the minimum of the validation loss, because the loss reaches a plateau while the extreme indices continue to drift (Section~\ref{sec:training}). The generative baselines leave considerably more to be set by hand. GANs require the generator and the discriminator to be kept in balance, including their relative learning rates \citep{mescheder_2018}, diffusion models depend on the noise schedule and on the number of sampling steps \citep{mardani_2025,rampal_2026a}, and flow-matching models depend on the scheduler and on the number of function evaluations used to integrate the flow \citep{rampal_2026a}.

The architecture is also straightforward to scale. The mapping from the large-scale predictors to the regional field is learned in the Transformer blocks of the encoder, where self-attention allows every token to draw on the whole predictor domain (Section~\ref{sec:Encoder-Decoder}). Model capacity and computational cost can therefore be adjusted through the number of blocks and the patch size (Section~\ref{s:downvit}), for instance by using a deeper encoder for domains with more complex precipitation regimes. Larger transformers are also more sample-efficient, reaching a given loss with fewer training examples \citep{kaplan_2020,zhai_2022}. However, vision transformers lack the spatial inductive bias of convolutions and can require more data than CNNs when training examples are scarce \citep{dosovitskiy_2020,steiner_2022}. This limitation is of secondary importance for RCM emulation, where the training data are drawn from the growing archive of regional climate simulations. The new driving experiments of CMIP6 and CMIP7, including runs at higher resolution than earlier global ensembles \citep{eyring2016overview,dunne_2025}, together with the extension of CORDEX downscaling to further domains, will keep increasing the amount of data available for training.

The results presented in this paper show that DownViT is under-dispersive (Section~\ref{sec:calibration}). For both wet and heavy-precipitation days, the spread--skill curve lies below the $1{:}1$ line and the rank histograms are U-shaped, with roughly half of the pooled target falling outside the range of the ten members (Figure~\ref{fig:AlpesCalib}). Similar behaviour, including even more pronounced underdispersion, has been reported for other generative models. CorrDiff is mostly under-dispersive \citep{mardani_2025}, GAN and VAE--GAN ensembles for stochastic precipitation downscaling are slightly under-dispersive, including in the extreme tail \citep{harris_2022}, and a generative precipitation nowcasting model is under-dispersed relative to an operational ensemble method \citep{ravuri_2021}. \citet{schillinger_enscale_2025} likewise find imperfect calibration across several generative downscaling methods, with under-dispersion for analogue resampling and dispersion errors for a GAN.

The spread generated by DownViT is not a uniform noise level, but changes with precipitation regimes conditioned by the predictors. It concentrates on the spatial precipitating structures and is negligible where precipitation is absent, so that the members generally agree on the broad spatial structure and differ mainly in its local scale and intensity (Figure~\ref{fig:AlpesMembers}). At the seasonal scale, spread is smallest in winter and largest in summer and autumn (Figure~\ref{fig:AlpesSpreadSeason}), the latter being the seasons where precipitation is more convective and less constrained by large-scale predictors (Section~\ref{sec:mainfindings}). DownViT therefore generates more uncertainty where and when the large-scale predictors constrain precipitation least, and this dispersion allows members to retain intensity peaks that the deterministic baseline attenuates.

Overall, these results show that a CRPS-trained Vision Transformer is a practical alternative to more complex generative models for precipitation downscaling. Compared with the deterministic baselines, DownViT recovers the upper tail and the fine-scale variability of precipitation with only a marginal increase in RMSE, and within the CORDEX-ML-Bench it outperforms the deterministic models and remains competitive with the generative ones. This performance is achieved with a model controlled mainly by a single loss weight, which on one H200 trains in about 2~h and runs in about 5~s per simulated year.

\acknowledgments
This work was partially supported by the project ATLAS2 (PID2024-162703OB-I00) funded by MCIN/AEI/10.13039/501100011033 and by ERDF/EU.

\availstatement
All the data used in this study are publicly available and require no additional processing beyond what is described in Sect.~\ref{sec:data}. The predictor and predictand fields for the European Alps domain (ALPS) are distributed through the \textit{CORDEX-ML-Bench} companion dataset \citep{rampal_2026b}, permanently archived on Zenodo at \url{https://doi.org/10.5281/zenodo.20985924}. The archive provides the pre-processed large-scale predictors and high-resolution precipitation predictands on a common grid. The specific subsets, train/validation/test splits, and experimental configurations used here follow the definitions given in \citet{rampal_2026a}, so that the experiments can be reproduced exactly as presented. The code for reproducing the results in this paper is publicly available in \textit{deep4downscaling}\footnote{\url{https://github.com/SantanderMetGroup/deep4downscaling}}, an open-source package for deep learning-based statistical downscaling. The package provides a growing collection of architectures, loss functions, and training utilities that share a common interface, and all experiments in this paper are built on it.

\pagebreak


\bibliographystyle{ametsocV6}
\bibliography{references}

\end{document}